\documentclass[letterpaper, 10 pt, journal, twoside]{IEEEtran}

\IEEEoverridecommandlockouts

\usepackage{csvsimple}
\usepackage{amssymb,amsmath}

\usepackage{booktabs}
\usepackage{algorithm}
\usepackage[noend]{algorithmic}
\usepackage{wrapfig}
\usepackage[sort&compress,numbers,sectionbib]{natbib}
\usepackage{booktabs}
\usepackage[small]{caption}
\usepackage{subcaption}
\usepackage{graphicx}

\usepackage{verbatimbox}
\usepackage{multirow}
\usepackage{balance}
\usepackage{tabularx}
\usepackage{subcaption}
\usepackage{wrapfig}
\usepackage{xspace}
\usepackage{bm}
\usepackage{bbm} 
\usepackage{pifont} 

\newcommand{\figref}[1]{Fig.~\ref{#1}}

\usepackage[hyphens]{url}

\usepackage[dvipsnames]{xcolor}
\definecolor{myred}{RGB}{215,48,39}
\definecolor{myblue}{RGB}{69,117,180}
\definecolor{myorange}{RGB}{252,141,89}
\definecolor{mylightblue}{RGB}{145,191,219}

\definecolor{MYlightblue}{RGB}{217,95,2}
\definecolor{MYdarkblue}{RGB}{117,112,179}
\definecolor{MYgreen}{RGB}{27,158,119}

\usepackage{hyperref}
\hypersetup{bookmarksopen,bookmarksnumbered,
pdfpagemode=UseOutlines,
colorlinks=true,
linkcolor=MYdarkblue,
anchorcolor=MYdarkblue,
citecolor=MYdarkblue,
filecolor=MYdarkblue,
menucolor=MYdarkblue,
urlcolor=MYdarkblue,
breaklinks=true
}

\usepackage{color,soul}
\usepackage{svg}

\newcommand{\xxnote}[3]{}
\ifx\hidenotes\undefined
  \usepackage{color}
  \renewcommand{\xxnote}[3]{\color{#2}{#1: #3}}
\fi

\usepackage[normalem]{ulem}
\useunder{\uline}{\ul}{}

\expandafter\def\expandafter\normalsize\expandafter{%
     \normalsize
     \setlength\abovedisplayskip{1pt}
     \setlength\belowdisplayskip{1pt}
     \setlength\abovedisplayshortskip{1pt}
     \setlength\belowdisplayshortskip{1pt}
}

\usepackage{bm}


\usepackage{pgfgantt}

\usepackage{capt-of}
\makeatletter
\let\@oldmaketitle\@maketitle
\renewcommand{\@maketitle}{\@oldmaketitle
  \vspace{1em}
  \noindent\includegraphics[width=\linewidth]{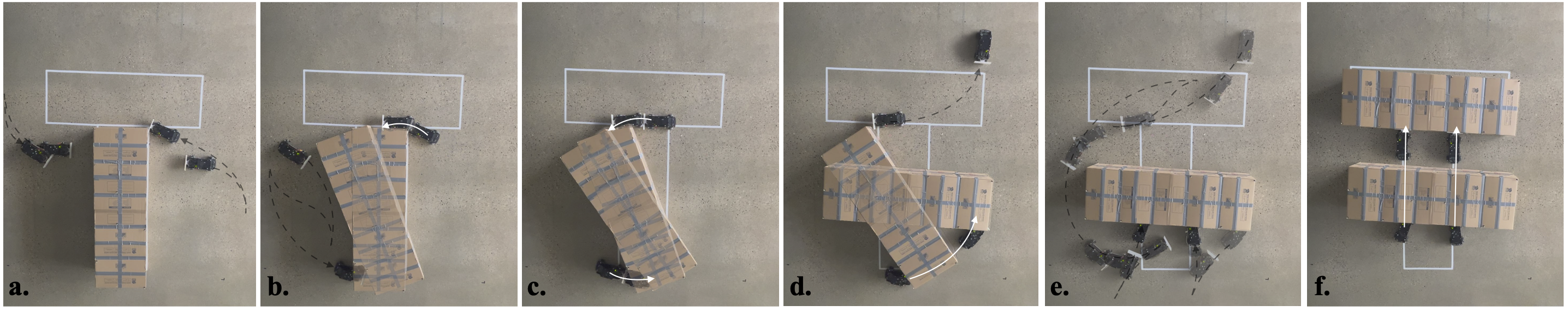}
  \setcounter{figure}{0}
  \captionof{figure}{Excerpt from our experiments, demonstrating our system on two car-like robots collaboratively pushing an object to a goal pose. Our system: plans a collision-free object path as a sequence of arcs exploiting sticking, sliding, and corner contacts; finds an optimal robot placement distributing the pushing load to robots for each arc; passes corresponding paths to robots for execution.}
  \label{fig:hw_main}
  \vspace{-2em}
}
\makeatother

\newcommand{\pmstd}[1]{\,{\scriptsize\ensuremath{\pm}#1}}

\title{\LARGE Collaborative Pushing with Car-Like Robots via Contact Multimodality}
\author{Shambhavi Singh and Christoforos Mavrogiannis\thanks{Authors are with the Robotics Department, University of Michigan, Ann Arbor, USA. Email: \texttt{\{shasingh, cmavro\}@umich.edu}.}}

\begin{document}
\maketitle

\begin{abstract}
We study how teams of constrained robots can collaboratively push large objects in constrained environments, a challenging problem requiring multirobot coordination under kinematic, geometric, and physical constraints.
Prior work on large object rearrangement assumes 
robots can grasp or enclose the object, move holonomically at the contacts, or push with sticking contact. 
Our key insight is that incorporating contact multimodality in pushing, such as sticking, sliding, and corner point contacts, allows constrained robots to push objects through tight curves and confined spaces.
To this end, we describe a system that characterizes the boundary of feasible object motions under multiple contact modes to plan a collision-free, physically realizable object path as a sequence of arcs.
For each arc, our system distributes the pushing load between robots, repositions robots if necessary, and executes the push.
We consider an experimental setup involving pushing large objects with teams of car-like robots. In simulation, our system outperforms two learning-based baselines and a multirobot extension of stable pushing in tracking a given pushing path. In four challenging scenarios specified only by a goal pose, our system succeeds in pushing the object to the goal in 93\% of 400 simulated trials.
Hardware demonstrations on a pair of 1/10 scale robot cars illustrate the efficacy of our system, and our integrated system succeeds in 90\% of the 30 trials. Videos from our experiments can be found at~\url{https://youtu.be/7-8me2HPnNA}.
\end{abstract}

\begin{figure*}
\centering
\includegraphics[width=0.95\linewidth]{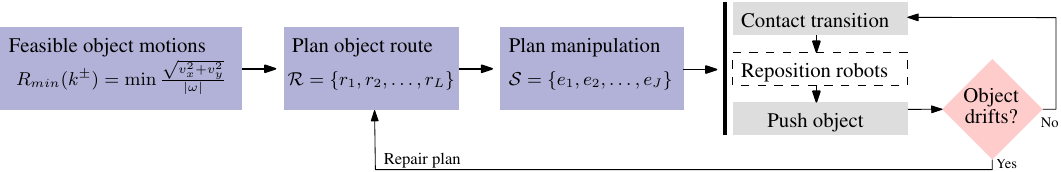}
\caption{
System overview. Given start and goal poses of the object, start poses of the robots, and a map, the object route planner finds a route of arcs and pivots within the feasible object motions, and the manipulation planner assigns a formation to each arc or pivot and plans repositioning paths between them. Robots then push the object, and the manipulation plan is repaired when the object drifts.
}
\label{fig:overview}
\end{figure*}

\section{Introduction}
Moving large payloads involves careful coordination among teams of human experts. For example, teams of tugboats are routinely operated by humans to tow cargo ships for precise docking maneuvers; teams of front-loaders and excavators are used at disaster sites to move debris; teams of large vehicles have been used for long distance relocation of a research base on the Antarctic continent~\citep{bas2018movinghalley}. Challenging site conditions subject operators to health risks, and contribute to a shortage of skilled workers~\citep{melenbrink2020onsite}. 

Automating machinery such as trucks, bulldozers, and tugboats could help address these challenges, enabling autonomous rearrangement and assembly in adverse or remote locations. These vehicles are severely limited in how they move and manipulate: they are often nonholonomic, and they interact with objects through \emph{nonprehensile} primitives such as pushing, rolling, and sliding, which are governed by frictional contact. These constraints in turn restrict the motion of the manipulated object, so tight corridors and sharp turns can be impossible to push through. Prior work on collaborative nonprehensile manipulation has mainly used omnidirectional~\citep{shaoul2025gco} or quadrupedal~\citep{feng2025mapush} robots, which can move sideways to correct errors in object position and thus avoid many of these restrictions. Moreover, stable pushing~\citep{lynch1996stable}, a practical paradigm in which the robot maintains sticking contact with the object, does not scale easily to multirobot systems: requiring every robot to maintain sticking contact limits the object to arcs that all robots can simultaneously track, forcing frequent and costly repositioning~\citep{ebel2024cooperative}.

Our key insight is that a formation does not need to maintain sticking contact throughout a push. By allowing each robot to harness sliding and corner contacts, we can effectively increase object maneuverability, enabling traversal through constrained passages while reducing the need for repositioning. To this end, we describe a system for a team of car-like robots to collaboratively rearrange a large object. The system plans the object's motion considering multiple contact modes, coordinates robots to execute it, and recovers when the object drifts from the plan. In summary, we contribute:

\begin{itemize}
    \item A quasistatic pushing model that extends stable pushing~\citep{zhou2019pushing, lynch1996stable} to multiple car-like robots that can each switch between sticking and sliding line contacts, and sticking point contact with their bumpers, with methods to compute feasible object motions. 
    \item A centralized planner that sequences object motions, distributes the pushing load across robots, and finds multirobot pushing actions that favor contact transitions over repositioning.
    \item A system that coordinates multiple car-like robots to rearrange a large object in constrained workspaces.
    \item Extensive simulated evaluations against recent baselines, and hardware demonstrations on a team of two 1/10-scale car-like robots.
\end{itemize}

\section{Related Work}
The task of rearranging large objects has motivated research on collaborative multirobot manipulation~\citep{525940}. Much of this work is \emph{prehensile}, using gripper-equipped dexterous arms~\citep{chen2022cooperativetaskmotionplanning} or formations of mobile robots that create a force-closure~\citep{culbertson2018decentralized} or form-closure~\citep{fink2008multi} grasp of the object. Prehensile manipulation scales poorly in large object manipulation: securely trapping the object while moving it imposes severe constraints on robot motion and robot team size that may make execution infeasible or impractical~\citep{bi2026alore,wang2004control}.

\emph{Nonprehensile} manipulation avoids these requirements by using physics, rather than grasping, to change the state of an object. A notable example is pushing: pushing mechanics have been modeled under quasistatic assumptions~\citep{goyal1991planar, howe1996practical} and used to derive robot motion constraints that keep the contact from sliding~\citep{lynch1996stable}. The object motions achievable with sticking contact can be characterized as a motion cone and used as a planning primitive~\citep{chavandafle2020motioncones}, but sticking contact limits where the object can be pushed. By also modeling sliding under quasistatic assumptions, robot actions can switch between sticking and sliding contact~\citep{hogan_feedback_2016, moura2022non}. These models have enabled pushing with an omnidirectional~\citep{shaoul2025gco}, differential-drive~\citep{tang2024unwieldy}, or car-like robot~\citep{kuo_stable_2024, ahn2025relopushmultiobjectrearrangementconfined}.

Pushing an object with a team of mobile robots further requires coordinating forces and trajectories. Robots may need to disconnect from and reconnect with the object~\citep{graesdal2024towards}, which corresponds to transit paths between transfer paths~\citep{simeon2004manipulation}, and in constrained spaces the planner must also ensure that contacts are reachable~\citep{lindzey2015feasible}. Centralized methods often optimize these reconnections to distribute the pushing load among robots~\citep{tang2024polytopic, 9982177}. Decentralized methods instead use multirobot controllers in which robots take turns pushing~\citep{525940, lee2025switching}, follow a leader~\citep{forceants2016}, or move in a formation~\citep{culbertson2018decentralized, fink2008multi}. 


Coordination is even harder for nonholonomic robots. Prior work has addressed this challenge through end-effector attachments that allow holonomic control at the contact point~\citep{forceants2016, 1545269}, and force-closure formations that grasp the object~\citep{976240, 1014709}. \citet{ebel2024cooperative} relax some of these constraints with differential-drive robots that push using sticking contact, but their robots must stop and reorganize whenever the sticking-contact formation becomes infeasible, relying on open space and turning in place to reposition. Methods that assume holonomic control at the contact~\citep{tang2024polytopic, shaoul2025gco, tang2025pushingbots} are also difficult to adapt to nonholonomic robots, because doing so requires adapting each module for generating a multirobot formation, repositioning robots, and planning the pushing path. Multiagent reinforcement learning (MARL) offers another approach by training shared decentralized policies for collaborative manipulation, and has recently been applied to teams of quadrupeds~\citep{pandit2025decplm, feng2025mapush}. 


\section{Multirobot Pushing Using Car-like robots}
We consider $N$ car-like robots in a planar workspace with static obstacles. Robots follow rear-axle, simple-car kinematics, where $x^i=(q^i, \theta^i) \in SE(2)$ represents rear-axle position and heading, and $v^i, \delta^i$ represent the control action of speed and steering for a robot $i \in \{1 \dots N\}$. Robots are equipped with flat-surface front bumpers for pushing. The goal of the robots is to collaboratively push a large convex rigid object at $x^{obj}=(q^{obj}, \theta^{obj}) \in SE(2)$ from a start pose to a goal pose while avoiding collisions. Our objective is to design an autonomous system that coordinates multirobot behavior to accomplish this goal. We assume knowledge of the map, object parameters like mass, size and coefficient of friction, and real-time poses of the objects and robots. 
\section{Modeling Collaborative Pushing}
\label{sec:manipulation_strategy}
We model when a formation of car-like robots can push an object along a given motion. We then use this model to characterize feasible object motions and choose multirobot formations that are robust to local parameter uncertainty.

\subsection{Quasistatic Pushing Model}
\label{sec:pushing_model}
\begin{figure}[t]
\centering
\includegraphics[width=\linewidth]{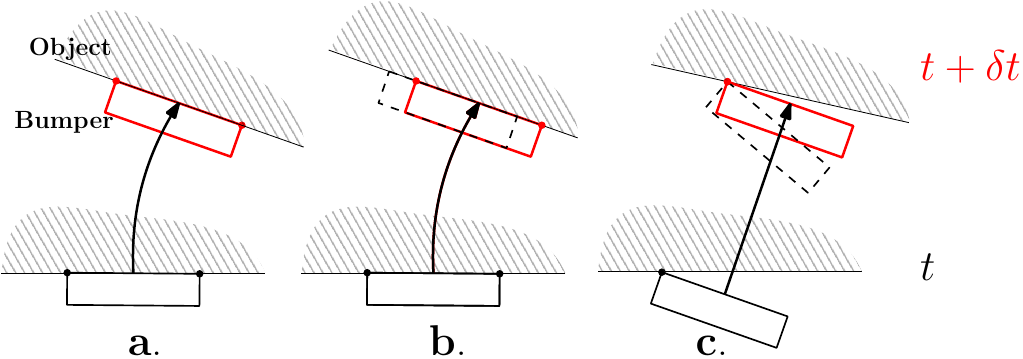}
\caption{Contact modes between the robot's front bumper (outlined) and the object (shaded): (a) sticking line, (b) sliding line, and (c) sticking point contact. Arrows show the bumper's motion from time $t$ (black) to $t + \delta t$ (red). In (b) and (c), the dashed outline shows where the bumper would be at $t + \delta t$ had it moved rigidly with the object in sticking contact.}
\label{fig:pushing_model1}
\end{figure}

Each robot's front bumper can either be aligned with a face of the object or inclined to it~(\figref{fig:pushing_model1}). In the first case, the bumper makes contact over its full width, making \emph{line} contact, which can be modeled as two points at the corners of the bumper~\citep{lynch1996stable}; we model contacts that can either stick to the object or slide laterally. In the second case, where the bumper is inclined to the object's face, it makes a \emph{point} contact through a corner, which can be modeled as one point about which the bumper's inclination can change while sticking~\citep{peshkin1988motion}. A robot can be in one of three \emph{contact modes}: sticking line, sliding line, or sticking point contact. We denote the contact of robot $i\in\{1,\dots, N\}$ with the object as $\mathbf{p}^i = \{p^{ic}\}$: two for a line contact ($c = 1, 2$) and one for a sticking point contact ($c = 1$). Contact forces $f^{ic}$ act at these points and must produce a net wrench $\mathbf{w}_{obj} = [f_x, f_y, M]^\top$ on the object that overcomes object-floor friction. Under quasistatic conditions, inertial forces are negligible and the space of admissible wrenches can be described by a limit surface $\mathcal{L}$~\citep{goyal1991planar}. The object's twist is normal to the limit surface $\mathcal{L}$ at $\mathbf{w}_{obj}$. For an object with a uniform pressure distribution at the base, $\mathcal{L}$ can be approximated as an ellipsoid~\citep{howe1996practical}.

\subsection{Multirobot Pushing Formations}
\label{subsec:formations}
We define a multirobot pushing \emph{formation} as a tuple $\mathbf{x} = (k^i, \mathbf{p}^i, \theta^i, s^i\mid_{i=1}^{N})$ where $k^i$, $\mathbf{p}^i$, $\theta^i$ represent the face pushed by robot $i$, its contact points, and its heading respectively, and $s^i$ differentiates between its contact modes, with $s^i = 0$ for sticking (i.e., contact force lies inside the friction cone); $s^i = \pm 1$ for sliding in either direction, or sticking at the friction limit (i.e., force lies on either boundary of the friction cone). 
A formation can push an object along a twist $(v_x, v_y, \omega)$ if contact forces and robot motions satisfy:
\begin{equation}
\label{eq: limit_surface}
\mathbf{w}_{obj} \in \mathcal{L}, \quad (v_x, v_y, \omega)^\top \parallel \nabla\mathcal{L}(\mathbf{w}_{obj})\mbox{,} 
\end{equation}
\begin{equation}
\label{eq: wrench_coupling}
\mathbf{w}_{obj} = [\sum_{i,c} f^{ic};\ \sum_{i, c} (p^{ic} - q^{obj}) \times f^{ic}]\mbox{,} 
\end{equation}
\begin{equation}
\label{eq: contact_geometry}
|p^{ic}_{\mathrm{t}}| \leq L_k - \epsilon_\ell, \quad |\phi^i| \leq \phi_{\max}\mbox{,}
\end{equation}
\begin{equation}
\label{eq: sticking_sliding}
|f^{ic}_{\mathrm{t}}| \leq \mu_s f^{ic}_{\mathrm{n}}, \quad f^{ic}_{\mathrm{t}} = -s^i \mu_s f^{ic}_{\mathrm{n}} \ \text{if}\ s^i \neq 0\mbox{,}
\end{equation}
where eq.~\eqref{eq: limit_surface} constrains the resultant wrench~\eqref{eq: wrench_coupling} to lie on the limit surface with the object twist along its normal, eq.~\eqref{eq: contact_geometry} constrains contact to lie within a margin $\epsilon_\ell$ of the face $k$ with half-length $L_k$, and bounds the inclination $\phi^i$ of a point contact to the face, and eq.~\eqref{eq: sticking_sliding} keeps contact forces within the friction cone for $s^i=0$, and on its boundary opposing sliding for $s^i \neq 0$, where the contact may slide with velocity $g^i$, with a bumper-object friction coefficient $\mu_s$~\citep{mason2001mechanics}. For an object twist to be realizable via pushing, robots must also maintain their contact modes as the object moves while turning within steering limits. We enforce kinematic constraints in addition to eqs.~(\ref{eq: limit_surface})--(\ref{eq: sticking_sliding}) but omit their equations for brevity.


\subsection{Deriving the Set of Feasible Object Motions}
\label{subsec:feasible_radius}
Our modeling assumptions and robot kinematic constraints limit object maneuverability. We assume two object motion categories, defined as twists in the object frame at its center of mass (COM): an \emph{arc}, when pushed along a circular path; and a \emph{pivot}, when rotated about the COM.

We first consider \emph{arcs} for each object face $k$, defined as object twists with $(v_x, v_y) \cdot \mathbf{n}_k \geq 0$, where $\mathbf{n}_k$ is the inward normal of $k$. 
Which arcs can be pushed depends on the formation. A fixed formation has a convex cone of feasible twists, like the motion cone of a single pusher~\citep{mason2001mechanics, lynch1996stable}, so each formation can push along a range of arcs. A formation that pushes along both an arbitrary arc and a straight line $(\mathbf{n}_k, 0)$ also pushes along every twist in between. 

For each face $k$, we aim to find a continuous range of feasible object twists, over all formations, that is bounded by the twist with the tightest arc. First, we find all formations that can push the object straight along $\mathbf{n}_k$, i.e., for which:
\begin{equation}
\label{eq: straight}
\textrm{find } \mathbf{z}_0 \quad \textrm{s.t.} \quad (v_x, v_y, \omega) = (\mathbf{n}_k, 0),\ \textrm{Eqs.}~\eqref{eq: limit_surface}\text{--}\eqref{eq: sticking_sliding}
\end{equation}
has a solution, where $\mathbf{z}_0$ contains the contact forces and the robots' control inputs and sliding velocities. We denote the set of these formations by $\mathcal{X}_0$. 
For each face $k$, the tightest arc that any formation in $\mathcal{X}_0$ can push bounds the curvature of the COM's path. We find the radius $R_{\min}(k^\pm)$ of this arc, for both directions of rotation, by solving a mixed-integer quadratically constrained program (MIQCP):
\begin{align}
\label{eq: objective}
\mathbf{z}^* =\quad & \arg\min_{\mathbf{z}} \tfrac{\sqrt{v_x^2 + v_y^2}}{|\omega|} \\
\textrm{s.t. }\quad & (v_x, v_y) \cdot \mathbf{n}_k \geq 0,\ \mathbf{x} \in \mathcal{X}_0,\ \textrm{Eqs.}~\eqref{eq: limit_surface}\text{--}\eqref{eq: sticking_sliding}, \notag
\end{align}
where $\mathbf{z}$ contains the object twist, the formation, the contact forces, and the robots' control inputs and sliding velocities.

Next, we check whether the object can \emph{pivot} by solving eqs.~\eqref{eq: limit_surface}--\eqref{eq: sticking_sliding} for the twist $(0, 0, \pm 1)$. 

\subsection{Formation Optimization}
\label{subsec:load_opt}
\label{subsec:finite_horizon}
We want to find a robot formation capable of applying a wrench on the object resulting in a desired twist, and while we assume knowledge of the object's mass, pressure distribution, and floor friction, in practice, small errors over those parameters lead to 
deviations from the desired twist while pushing. To account for that, we prefer formations that can realize a range of wrenches around the required one.

Errors in mass and floor friction scale the required wrench by a constant factor, since the floor's friction force and moment are proportional to both. 
Robots can compensate by adjust the applied force by adapting their duty cycle during execution, but only until their wheels slip at the traction limit, so a lower planned force will leave more room for error. 
Thus, we find a formation that minimizes the largest normal force at any contact~\citep{cheng1991optimal}. Errors in the pressure distribution instead change the moment relative to the forces, which cannot be corrected by scaling the applied force. We therefore require the formation to realize the range of moments $M \pm \epsilon_M$, where $\epsilon_M$ is a fraction of $M_{\max}$, the maximum quasistatic frictional moment on the object. 

A desired object twist $(v_x^*, v_y^*, \omega^*)$ requires the wrench $[f_x, f_y, M]^\top$ through eq.~\eqref{eq: limit_surface}, and we combine the min--max normal force objective with the moment range $M \pm \epsilon_M$ to find a formation $\mathbf{x}$ by solving as an adjustable robust program~\citep{ben2004adjustable}:
\begin{equation}
\label{eq: load_objective}
(\mathbf{x}^*, \mathbf{u}^*) = \arg\min_{\mathbf{x},\, \mathbf{u}}\ w_g \sum_i |g^i| + \max_{i, c,\,\epsilon_M} f^{ic}_\mathrm{n}(\epsilon_M)
\end{equation}
\begin{align}
\label{eq: momemnt_disturbance} 
\textrm{s.t.} \quad & \mathbf{w}_{obj} = [\,f_x,\ f_y,\ M \pm \epsilon_M\,]^\top, \\ 
\nonumber \quad & \textrm{Eqs.}~\eqref{eq: wrench_coupling}\text{--}\eqref{eq: sticking_sliding}
\end{align} 
where $\mathbf{u} = (g^i, v^i, \delta^i|_{i=1}^{N})$ contains the robots' sliding velocities, speeds, and steering, which must also satisfy kinematic constraints. Eq.~\eqref{eq: load_objective} minimizes the largest normal force plus the sum of sliding velocities weighted by $w_g$, since sliding moves contact points toward the edge of their face and shortens how long the formation can push. 

\section{A System for Collaborative Pushing\\ with car-like robots}
\label{sec:system}

We design a system for planning and executing rearrangement tasks with teams of car-like robots (\figref{fig:overview}). Our system takes as input a map, start and goal poses for an object, and start poses for robots; plans an object route abiding by object motion constraints; generates a sequence of robot paths that result in the desired object motion via pushing; passes these paths for execution to path-tracking controllers on robots; and repairs the plan when the pushed object drifts. 

\subsection{Object Route Planner}
\label{subsec:object_planner}
We formulate the object motion planning problem as finding an object route $\mathcal{R}=\{r_1, r_2, \ldots, r_L\}$, where each segment $r_l$ connects two intermediate object poses $x^{obj}_{l-1}$ and $x^{obj}_{l}$ with $x^{obj}_0$ the start pose and $x^{obj}_L$ the goal pose.
A segment is either an arc of curvature $|\kappa_l| \le 1/R_{\min}(k_l)$ pushed along face $k_l$, or a pivot. 
Arcs are tracked at nominal speed $v_\mathrm{arc}$ and pivots at angular velocity $\omega_\mathrm{pivot}$. We first connect the start and goal poses analytically with a combination of these segments and check for collisions of the object, inflated by a motion-dependent margin, with obstacles in the environment. If none of the connections are collision-free, we sample from a discrete set of feasible object motions and use a sampling based planner to grow a tree of candidate object poses.

\subsection{Formation Sequence Planner}
\label{subsec:mani_search} 
We find a sequence of formations to push the object along the planned route. 
For each segment, we can compute the required object twist and horizon to push the object. However, formations may not stay valid for a whole segment: as robots push, their contact points and headings evolve, and a formation can lose its ability to push before the segment ends. Within each segment, we therefore switch formations, choosing the switches that take the least total time. Robots switch either by repositioning to new pushing poses or by a contact transition, which changes contact modes at their current poses. 

We search over a directed graph whose nodes pair an object pose with a formation, and edges $e_j$ switch robots to a new formation and push the object with it to the next node. To find the next node, we integrate the object and robot motion forward in time until the object reaches the end of its segment or the formation becomes infeasible, such as, when a contact point reaches the margin of its face, a bumper reaches its inclination bound (eq.~\eqref{eq: contact_geometry}), or a robot reaches its steering limit. We minimize the total time of pushing and repositioning:
\begin{equation}
\mathcal{S}^* = \arg\min_{\mathcal{S}:\,x^{obj}_0 \to x^{obj}_L}\ \sum_{j=1}^{J} \tau_j + T_j,
\label{eq: planner}
\end{equation}
where $\tau_j$ is the pushing time of $e_j$ and $T_j$ the repositioning time before it, found by the multirobot planner. Since a contact transition has $T_j=0$, the search favors transitions over repositioning. Evaluating an edge requires a repositioning plan and collision checks along the pushing and repositioning paths, using convex footprints of the robots and object. 


If no sequence reaches the goal, the object route planner finds a new route~(Alg.~\ref{alg: execute}, line~\ref{line:replan}).


\begin{algorithm}[t]
\caption{Push and Repair}
\label{alg: execute}
\begin{algorithmic}[1]
    \REQUIRE {Map, poses $x^{obj}$, $x^{obj}_{goal}$, $x^{1} \dots x^{n}$}
    \STATE $\mathcal{S} \gets$ \textsc{Plan}$(x^{obj}, x^{obj}_{goal})$ \hfill Secs.~\ref{subsec:object_planner}--\ref{subsec:mani_search}
    \WHILE {$x^{obj}\notin\,x^{obj}_{goal}\pm\,\epsilon_{goal}$ \AND $\mathcal{S}\,\neq\,\emptyset$} 
    \STATE {$e_j \gets$ first edge of $\mathcal{S}$; $\quad \mathbf{x}^* \gets$ formation of $e_j$}
    \WHILE {$e_j$ not complete \AND object at $x^{obj}$ within tolerance for $e_j$} 
    \IF {a robot is off its contact in $\mathbf{x}^*$ by more than a tolerance} \label{line:contact}
    \STATE {\textsc{Reposition} that robot \hfill Sec.~\ref{subsec:coordination}}
    \ELSE
    \STATE \textsc{Push}: $v^{i}, \delta^i$ 
    \hfill Sec.~\ref{subsec:coordination}
    \ENDIF
    \ENDWHILE
    \IF {$e_j$ complete} \label{line:drift}
    \STATE $\mathcal{S} \gets \mathcal{S}\setminus e_j$
    \ELSIF{\textsc{Repair}$(x^{obj}, \mathcal{S})$ path exists}
    \STATE $\mathcal{S} \gets$ \textsc{Repair}$(x^{obj}, \mathcal{S})$ \hfill Sec.~\ref{subsec:repair} \label{line:repair}
    \ELSE \STATE $\mathcal{S} \gets \textsc{Plan}(x^{obj}, x^{obj}_{goal})$ \label{line:replan}
    \ENDIF
    \ENDWHILE
\end{algorithmic}
\end{algorithm}

\subsection{Multirobot Planning and Coordination}
\label{subsec:coordination}
Robots track their paths from the formation sequence plan with decentralized path tracking controllers, while a centralized coordination controller maintains the formation during pushing. 
The coordination controller maintains the pushing formation by ensuring that no robot tracks past the waypoint currently tracked by the object, and if a robot falls behind by more than a tolerance, the leading robot slows by a factor $\lambda \in (0, 1)$ until it catches up. 

Robots reposition to the pushing poses of the next arc or pivot when a robot loses contact during pushing~(Alg.~\ref{alg: execute}, line~\ref{line:contact}). 
We plan collision-free repositioning trajectories for all robots by casting this as an instance of multiagent pathfinding. Each instance finds a path to connect robots to their next assigned pushing pose. 

\subsection{Plan Repair}
\label{subsec:repair}
Unplanned sliding, and modeling errors make the object drift from the plan, so we execute it online with feedback (Alg.~\ref{alg: execute}). 
The coordination controller can overcome small errors in the motion of the object, but larger errors can quickly lead to failure if the robots keep tracking their assigned trajectories. When the object drifts or rotates more than tolerances 
$\epsilon_{push}$ or $\epsilon_\theta$~(line~\ref{line:drift}), we \emph{repair} the plan by generating a new path that connects back to the original pushing path~(line~\ref{line:repair}).
We iterate over the untracked waypoints of the assigned pushing path, and find the repair plan from the current pose of the object. By concatenating the repaired and untracked sections of the plan, we shorten the replanning horizon and speed up repair. 


\section{Evaluation}
\label{sec: evaluation}
We evaluate our system on \emph{trajectory tracking}, where a team of robots collaboratively push an object along a reference trajectory, and \emph{rearrangement tasks}, where robots push an object to a goal pose within a constrained workspace. 


\subsection{Experimental Setup}
\label{sec:setup}
We use 1/10-scale Quanser QCar robots with a 0.256m wheelbase, a 0.31rad steering limit and a 0.20m wide front bumper, both in simulation and on hardware. Hardware experiments on real robots are tasked with pushing two objects, 1.2m$\times$0.3m (5kg) and 2.0m$\times$0.7m (8kg). We model both objects with their measured parameters to simulate experiments in the MuJoCo physics engine, with an additional third 1.0m$\times$0.6m (5kg) object. We estimate the bumper-object friction coefficient as 0.8 with inclined plane test over 10 trials on the hardware platform and use it in simulation. 

\textbf{Implementation}. 
We solve the optimization problems of Sec.~\ref{subsec:feasible_radius} and~\ref{subsec:load_opt} with Gurobi (MIP gap 0.08, time limit 60s), which returns solutions in 0.01-0.1s. We tune $\epsilon_M = M_\mathrm{max}/3$ to stabilize the majority of errors in moment induced by our real-world objects. 
The object route planner runs RRT$^*$~\citep{karaman2011sampling} with $1500$ samples, and online replanning during repairs uses up to $500$ samples. 
We solve the multiagent pathfinding problem of Sec.~\ref{sec:system} with Priority-Based Search (PBS)~\citep{ma2019searching}, adapted for car-like robots in a confined space with static obstacles.
The controller runs at 50Hz with $\epsilon_{push}=L_k/10$ for the half-length $L_k$ of the longest face $k$ of the object and $\epsilon_\theta=10^\circ$, and each robot moves at up to 0.30m/s, slow enough that quasistatic conditions hold. Our system uses an Intel Core$^{\text{TM}}$ i7-13700 processor, and MARL baselines are trained on an A40 GPU. 


\textbf{Performance}.
We report the average progress along the reference (Prog.) and the success rate (SR) of reaching within 0.15m and 10$^\circ$ of the goal. We measure the cross-track position error (TP) and the yaw error relative to the closest reference tangent (TY), where the reference is the given trajectory in tracking tasks and the planned object route in rearrangement tasks. We count the repositions per trial, including plan repairs (Re.), and report the planning and execution times in seconds (PT, ET), where PT covers the full manipulation plan, including repositioning paths. Each trial in simulation adds uniform noise of $\pm$0.10\,m and $\pm$5$^\circ$ to the object's and robots' start poses.

\begin{table}[t]
    \centering
    \caption{Tracking the figure-eight reference with the 1.0m$\times$0.6m object and two robots, over 100 trials per method in MuJoCo.}
    \label{tab:tracking_methods}
    \footnotesize
    \setlength{\tabcolsep}{7pt}
    \resizebox{\columnwidth}{!}{%
    \begin{tabular}{l cccc}
        \toprule
        Method & Prog. (\%)\,$\uparrow$ & TP (m)\,$\downarrow$ & TY ($^\circ$)\,$\downarrow$ & Re.\,$\downarrow$ \\
        \midrule
        \multicolumn{5}{l}{\textit{Learning-based (MARL)}} \\
        AFT~\citep{pandit2025decplm} & 82.7\pmstd{3.4} & 0.96\pmstd{0.06} & 45.1\pmstd{5.3} & 41.5\pmstd{1.3} \\
        E2E~\citep{feng2025mapush}   & 53.7\pmstd{23.0} & 0.77\pmstd{0.09} & 82.3\pmstd{27.1} & 28.9\pmstd{3.6} \\
        \midrule
        \multicolumn{5}{l}{\textit{Model-based (ours and ablation)}} \\
        MSP~\citep{lynch1996stable} & 53.2\pmstd{33.5} & 3.31\pmstd{1.72} & 33.5\pmstd{16.4} & 88.9\pmstd{41.4} \\
        Ours & \textbf{93.7}\pmstd{17.7} & \textbf{0.35}\pmstd{0.06} & \textbf{9.4}\pmstd{1.2} & \textbf{4.35}\pmstd{1.69} \\
        \bottomrule
    \end{tabular}%
    }
    \vspace{4pt}
    \begin{minipage}{\columnwidth}
    \scriptsize
    \end{minipage}
\end{table}

\begin{table}[t]
    \centering
    \caption{Tightest arc radius (m) that two robots can sustain for at least 2\,s while moving with speeds up to 0.3\,m/s and turning at up to 0.1\,rad/s. Long and Short report radii of arcs pushing at the longer or shorter faces of the object. Dashes mark infeasible cases. }
    \label{tab:rmin}
    \footnotesize
    \setlength{\tabcolsep}{1pt}
    \resizebox{\columnwidth}{!}{%
    \begin{tabular}{c ccc ccc ccc}
        \toprule
        Objects & \multicolumn{3}{c}{$2.0\times0.7$\,m} & \multicolumn{3}{c}{$1.2\times0.3$\,m} & \multicolumn{3}{c}{$1.0\times0.6$\,m} \\
        \cmidrule(lr){2-4} \cmidrule(lr){5-7} \cmidrule(lr){8-10}
        Motion & Long & Short & Pivot & Long & Short & Pivot & Long & Short & Pivot \\
        \midrule
        Sticking line (MSP)   & 1.09 & --   & --  & 0.80 & --   & --  & 1.04 & --   & --  \\
        + Sliding line        & 0.92 & --   & --  & 0.80 & --   & --  & 1.04 & --   & --  \\
        + Sticking point (Ours) & \textbf{0.40} & \textbf{0.87} & \checkmark & \textbf{0.21} & \textbf{0.59} & \checkmark & \textbf{0.36} & \textbf{0.64} & \checkmark \\
        \bottomrule
    \end{tabular}%
    }
\end{table}

\begin{table*}
    \centering
    \caption{Tracking the figure-eight reference using our method with one, two or three robots available, evaluated for two object sizes over 100 trials per configuration in MuJoCo. }
    \label{tab:tracking_scale}
    \small
    \setlength{\tabcolsep}{4pt}
    \begin{tabular*}{\textwidth}{@{\extracolsep{\fill}}l rccc rr rccc rr}
    \toprule
    & \multicolumn{6}{c}{$1m\times0.6m$ object} & \multicolumn{6}{c}{$2m\times0.7m$ object} \\
    \cmidrule(lr){2-7} \cmidrule(lr){8-13}
    Robots & Prog. (\%)\,$\uparrow$ & TP (m)\,$\downarrow$ & TY ($^\circ$)\,$\downarrow$ & Re.\,$\downarrow$ & PT (s)\,$\downarrow$ & ET (s)\,$\downarrow$
           & Prog. (\%)\,$\uparrow$ & TP (m)\,$\downarrow$ & TY ($^\circ$)\,$\downarrow$ & Re.\,$\downarrow$ & PT (s)\,$\downarrow$ & ET (s)\,$\downarrow$ \\
    \midrule
    1 & 38.4\pmstd{24.5} & 3.65\pmstd{0.93} & 30.13\pmstd{3.9} & 137.8 & 0.57 & 379.4
            & 93.0\pmstd{10.7} & 1.22\pmstd{0.34} & 47.8\pmstd{11.9} & 34.1 & 0.62 & 307.9 \\
    2       & \textbf{93.7}\pmstd{17.7} & 0.35\pmstd{0.06} & \textbf{9.4}\pmstd{1.2} & 4.35 & 1.05 & 413.9
            & \textbf{99.5}\pmstd{0.1} & 0.44\pmstd{0.13} & \textbf{15.5}\pmstd{3.0} & 5.65 & 1.19 & 386.2 \\
    3       & 84.5\pmstd{25.6} & \textbf{0.31}\pmstd{0.11} & 11.9\pmstd{3.5} & \textbf{1.45} & 0.94 & 504.9
            & 95.4\pmstd{18.4} & \textbf{0.34}\pmstd{0.05} & 16.0\pmstd{3.3} & \textbf{3.80} & 1.33 & 476.8 \\
    \bottomrule
\end{tabular*}
    \vspace{4pt}
\end{table*}

\subsection{Trajectory Tracking: Comparative Evaluation}
\label{sec:eval-pushing-strategy}

We consider a reference trajectory, specified by a figure-eight that spans a 30m$\times$15m region, with a minimum turning radius of 3m. 
Our method approximates the trajectory as an object route (Sec.~\ref{subsec:object_planner}) using the trajectory's desired velocities. All methods push the 1.0m$\times$0.6m object with two robots and fall back on our robot repositioning and plan repair modules when a robot loses contact or a policy stalls.

\begin{figure}[t]
    \centering
    \includegraphics[width=\linewidth]{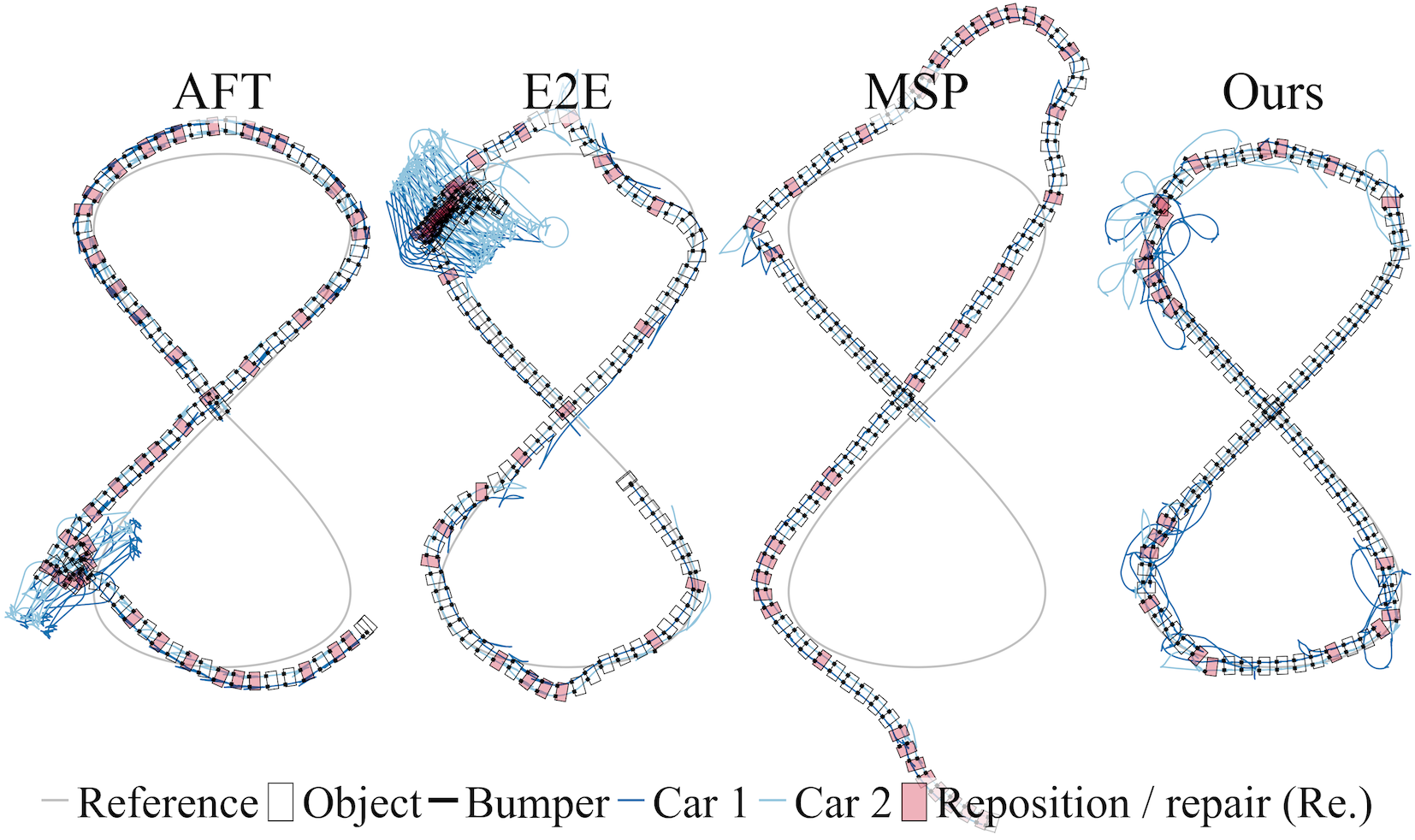}
    \caption{Object traces for one trial pushing the 1.0m$\times$0.6m object along the figure-eight reference (gray) with two robots in MuJoCo. AFT and E2E policies fail to rotate the object through a sharp turn, and pushing with the MSP model causes the object to drift even as robots maintain contact.}
    \label{fig:baselines}
\end{figure}


\textbf{Baselines}.
We compare our system against the following:

\emph{Multirobot Stable Pushing (MSP):} MSP is an ablation of our method extending stable pushing~\citep{lynch1996stable} to multirobot formations of car-like robots, similar to the extension to multiple differential drive robots~\citep{ebel2024cooperative}. We compute  pushing poses with the same objective of eq.~\eqref{eq: load_objective} with only sticking line contacts ($s^i = 0$ in eq.~\eqref{eq: sticking_sliding}). This isolates the effect of modeling sliding and contacts through a bumper's corners. 

\emph{End-to-End Pushing (E2E):} 
E2E adapts the decentralized pushing policy from the hierarchical MARL framework of~\citet{feng2025mapush}, developed for quadrupeds, to car-like robots. We  replace their subgoal generator with subgoals of the reference trajectory, and add a yaw alignment term to their reward. 
We train a shared decentralized policy with car-like robots in simulation, spawning each robot within $\mathcal{N}(0.45, 0.1)$m of the object to help discover pushing states. We train until the mean episode return converges, taking 300M steps (22h), and report the best of three seeds.

\emph{Approaching and Formation Tracking (AFT):} 
AFT adapts DecPLM~\citep{pandit2025decplm}, a decentralized MARL framework in which quadrupeds with arms pinch, lift and move an object while tracking commanded motions at assigned contact frames on the object. For pushing with car-like robots, we replace pinch-lift-move phases with approach-push. Robots learn the approach policy, which reaches the contact frame, and switch to a push policy, which tracks the desired motion at that frame. We train the approach policy using the same procedure described for E2E, and spawn robots in contact with any face of the object to train the push policy. The policies converge in 150M steps (10h) each. 


\begin{figure}
    \centering
    \includegraphics[width=\linewidth]{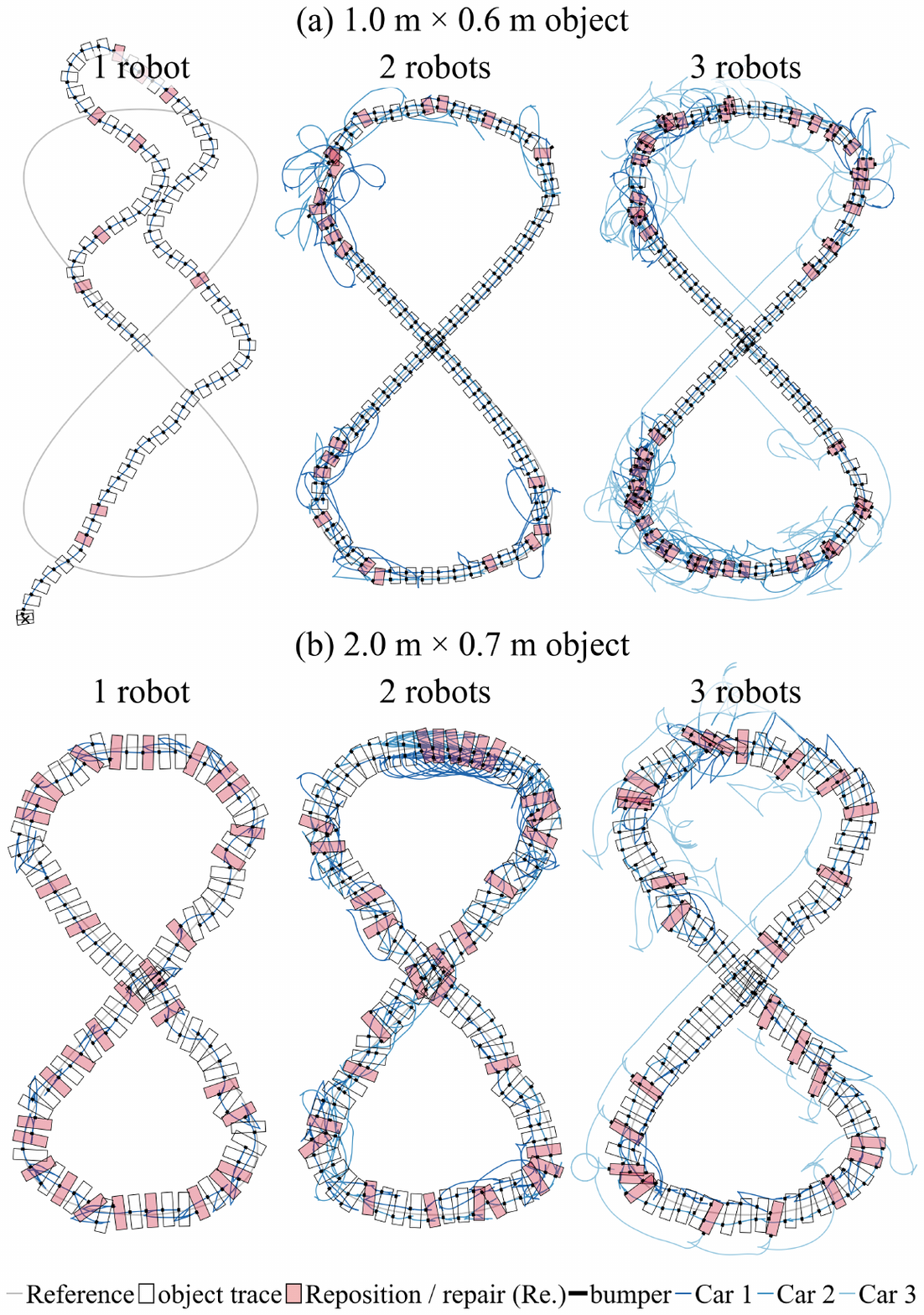}
    \caption{Object traces for our method pushing along the figure-eight reference marked in gray with one, two and three robots (left to right), for objects of two sizes in MuJoCo. While a single robot fails to push the 1.0m$\times$0.6m object, it succeeds in pushing a larger 2.0m$\times$0.7m object. Three robot teams reduce calls to Re., marked in red, by correcting object drift with the third robot. }
    \label{fig:teamandobj}
\end{figure}

\textbf{Results}. 
The figure-eight's tightest turn (3m) lies within MSP's feasible set, so this task tests whether robots can execute these steep but feasible arcs reliably. Under MSP, the object can only rotate about a point on all robots' rear-axle lines because of sticking line contact~(Table~\ref{tab:rmin}), so the robots reposition often: 88.9 versus 4.35 for our method. Table~\ref{tab:rmin} reports how our method lowers the minimum turning radius at the long face of every object, enables pivots, and enables pushing at the short face. 
On the tightest turns, the true friction moment can differ from the ellipsoidal limit surface's prediction by more than $\epsilon_M$ and robots using MSP cannot slide to absorb this error, so errors compound until either a robot loses contact or the object drifts from the reference.

E2E's reward function favors robot positions that push towards the subgoal while occluding the subgoal with the object, causing the policy to struggle with sharp turns where occlusion is not beneficial~(TY 82.3$^\circ$). In contrast, our method pivots the object with robots in sticking point contacts at opposite faces. Under AFT, the object slides away from the direction of rotation, so even when the commanded yaw is corrected, robots cannot steer it back to the reference (TY 45.1$^\circ$). Our method achieves the highest average Prog. with the lowest TP and TY and the fewest calls to reposition robots or repair plan (Re. 4.35). 

\begin{figure}
    \centering
    \includegraphics[width=\linewidth]{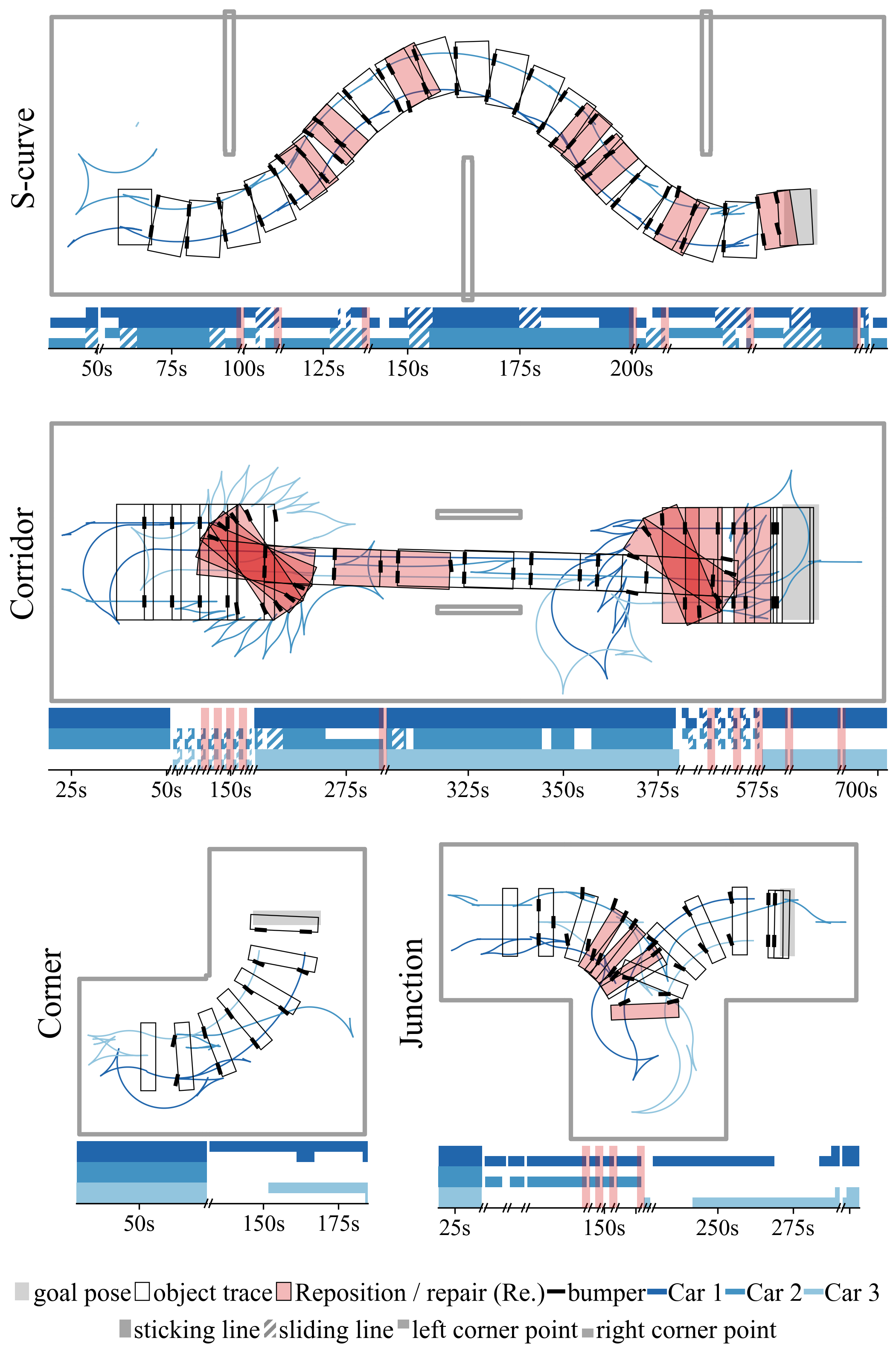}
    \caption{Object traces for our system in each environment with the goal pose marked in gray, where up to three robots collaborate to push objects around multiple corners (S-curve), through the narrow passages (Corridor), or rotate objects within the narrow hallways (Corner, Junction) in MuJoCo.}
    \label{fig:scenarios}
\end{figure}

\begin{figure*}
    \centering
    \includegraphics[width=\linewidth]{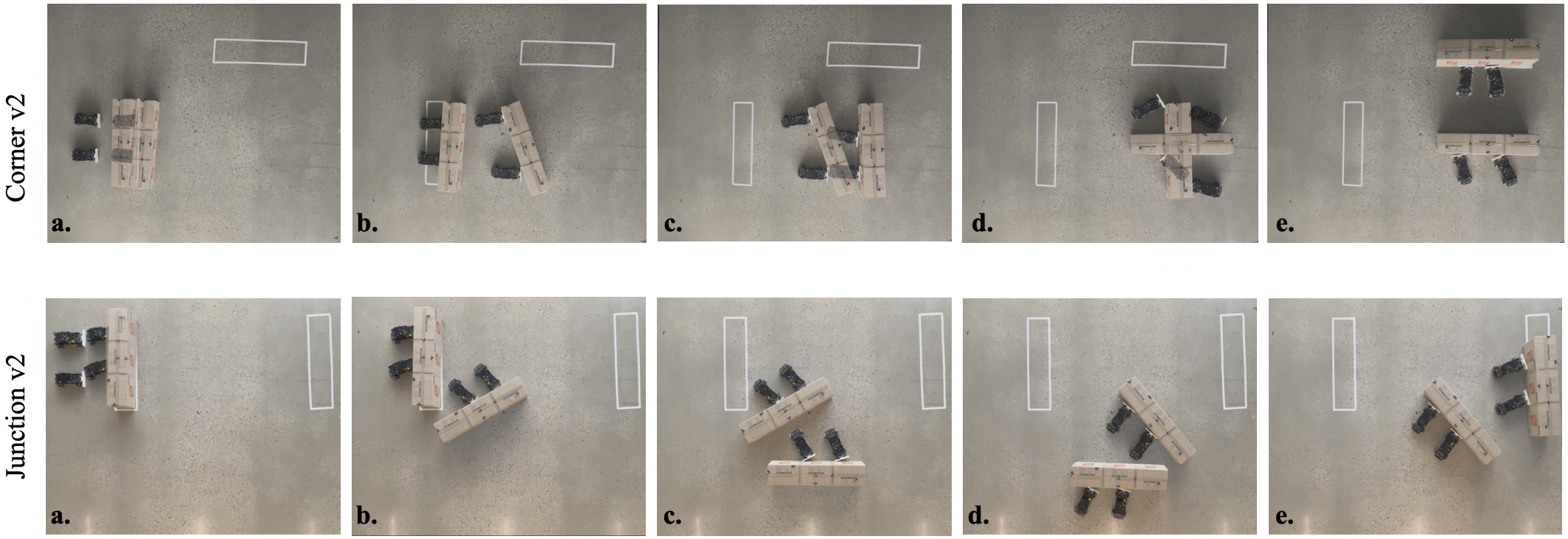}
    \caption{Hardware experiments in Corner v2 and Junction v2, smaller versions of the simulated environments, where two QCars push the 1.2m$\times$0.3m object. Snapshots (a)--(e) show each task in order, with the start and goal poses outlined in white. In both environments, the robots reposition between (c) and (d).}
    \label{fig:hw_scenarios}
\end{figure*}

\begin{table}
    \centering
    \caption{Performance of our integrated system in the four environments, over 100 trials per environment in MuJoCo. The system succeeds in 84--100\% of trials.}
    \resizebox{\linewidth}{!}{%
    \begin{tabular}{lrrrrrr}
    \toprule
    Environment & SR(\%)$\uparrow$ & TP (m)$\downarrow$
    & TY ($^\circ$)$\downarrow$ & PT (s)$\downarrow$
    & Re.$\downarrow$ & ET (s)$\downarrow$ \\
    \midrule
    S-curve  & 84 & $0.110 \pm 0.01$ & $4.81 \pm 0.11$ & 394 & 6.10 & 337  \\
    Corridor & 95 & $0.034 \pm 0.02$ & $0.40 \pm 0.04$ & 684 & 2.60 & 1217 \\
    Corner   & 100 & $0.096 \pm 0.03$ & $2.54 \pm 0.32$ & 227 & 2.50 & 216  \\
    Junction & 92 & $0.060 \pm 0.01$ & $1.60 \pm 0.17$ & 535 & 5.68 & 445  \\
    \bottomrule
\end{tabular}}
\label{tab:simulation}
\end{table}

\subsection{Trajectory Tracking: Handling Different Team Sizes}
\label{sec:eval-team-object}
We explore the ability of our method to handle more robots. To this end, we repeat the tracking task of Sec.~\ref{sec:eval-pushing-strategy} on the 1.0m$\times$0.6m object with three robots. To separate the effect of the number of robots from the pushing surface available on the object, we repeat the task on a larger 2.0m$\times$0.7m object with two and three robots. For both objects, we also execute single-robot instantiations as a reference.

\textbf{Results}.
On both objects, two robots track the reference with the highest progress (Table~\ref{tab:tracking_scale}). The planner generates two-robot formations even with three robots available, since they can sustain arcs over a longer horizon and yield a lower-cost plan. The third robot is used during execution in repair plans (\figref{fig:teamandobj}), where it corrects lateral drift, reducing Re. from 4.35 to 1.45 and from 5.65 to 3.80 and lowering TP on both objects. However, three-robot formations are only feasible over a short horizon, so robots can lose contact before fully correcting the error, and the two-robot formation that resumes pushing must then track from the remaining error. As a result, Prog. drops (93.7\% to 84.5\% and 99.5\% to 95.4\%) and TY increases. Interestingly, a single robot has a Prog. of 93.0\% pushing the 2m$\times$0.7m object compared to only 38.4\% when pushing the smaller object. We attribute this to the larger surface that keeps the robot in contact despite sliding and lets it apply a broader range of forces and moments.

\subsection{Rearrangement Tasks in Constrained Spaces}
\label{sec:eval-full-system}

We define four constrained environments, each with a start and goal pose for the object (\figref{fig:scenarios}). Up to three robots are available in each. In S-curve, the robots must push a 1.0m$\times$0.6m object across a large space with multiple corners. In Junction and Corner, they must push a 1.2m$\times$0.3m object through sections of narrow hallways; here Junction's goal specifies a $180^\circ$ rotation and Corner accepts a $90^\circ$ rotation in either direction. In Corridor, they must rotate a 2.0m$\times$0.7m object and push it through a narrow passage. We do not evaluate baselines in these environments: Corridor and Junction are infeasible because robots cannot pivot, and all baselines already fail on the figure-eight, whose turns are gentler than those in S-curve and Corner.

\textbf{Results}. Our system succeeds in 93\% of the 400 trials, ranging from 84\% in S-curve to 100\% in Corner (Table~\ref{tab:simulation}). In S-curve, the walls introduce states from which the object cannot be retrieved, such as being pushed into a wall, leading to the lowest success rate. Planning time is dominated by the manipulation planner with Corridor taking the longest due to multiple planned repositions during pivots, and a three robots formation to push through the narrow section where a third robot, in contact with the opposite face, reverses to stabilize the object's yaw. Corridor has the lowest TP and TY, consistent with the larger object and its mostly straight path. In Junction, the required rotation of $180^\circ$ at the goal forces a reposition to the opposite face at the T-point, requiring carefully planned object route and robot paths. In contrast, Corner requires the fewest Re. since the object can be pushed with continuous motion along an arc. But fewer Re. provide fewer opportunities to correct drift and result in a large position error.

\begin{table}
    \centering
    \caption{Performance of our integrated system on hardware over 10 trials per environment. Our system succeeds in 27 of 30 trials.}
    \resizebox{\linewidth}{!}{%
    \begin{tabular}{lrrrrrr}
    \toprule
         Environment & SR(\%)$\uparrow$  & TP\ (m)$\downarrow$  & TY ($^\circ$)$\downarrow$   & PT (s)$\downarrow$  & Re.$\downarrow$  & ET (s)$\downarrow$  \\
         \midrule
         Corridor v2 & 100 &  0.028 $\pm$ 0.019 & 1.6 $\pm$ 1.4 & 113 & 3.0 & 125 \\
         Corner v2 & 100 & 0.134 $\pm$ 0.064 & 11.3 $\pm$ 14.3 & 76 &  3.3 & 265 \\
         Junction v2 & 70 & 0.406 $\pm$ 0.163 & 15.6 $\pm$ 3.4 & 88 & 7.6 & 361 \\
         \bottomrule
    \end{tabular}
    }
    \label{tab:hardware}
\end{table}

\subsection{Hardware Experiments}

We deploy our system on two QCars in scaled-down versions of Corridor, Corner, and Junction (labeled v2) within a 3.2m$\times$4.0m lab workspace, where an OptiTrack motion capture system tracks the poses of the objects and robots. Each robot gradually increases its duty cycle if it detects no object motion while pushing, and reduces its speed if it detects wheel slip. Our system succeeds in 27 of 30 hardware trials (Table~\ref{tab:hardware}), including all trials in Corridor v2~(\figref{fig:hw_main}) and Corner v2~(\figref{fig:hw_scenarios}).
Tracking error is low in Corridor v2, while Corner v2 has a larger and more variable yaw error ($11.3\pm14.3^\circ$).
In Junction v2~(\figref{fig:hw_scenarios}), the system succeeds in 7 of 10 trials. The object is pushed along two arcs and incurs a larger tracking error.
Real world uncertainties in friction and pressure distribution make it harder for the system to correct errors lateral to the direction of pushing.

\section{Limitations}
Despite relaxing sticking-contact assumptions, our system only pushes the object using modeled contacts and transitions, and assumes knowledge of object parameters. A model-free component, such as a learned residual, can learn richer interactions and handle uncertainty in object parameters. 
Further, our system uses a motion capture system and a reliable network to get high-accuracy poses of the object and robots in real-time. 
Uncertainty in localization, mapping and communication is prevalent in real world settings, and robots cannot rely on a shared plan under such uncertainty. Future work aims to explore decentralized frameworks that let agents synchronize their actions without shared goals or assigned contact poses. Our results suggest that such frameworks could, like our centralized planner, plan for and exploit contact multimodality. 

\footnotesize
\balance
\bibliographystyle{IEEEtranN}
\bibliography{bibliography}

\normalsize
\end{document}